%% file: main_arxiv.tex
\documentclass{article} % For LaTeX2e
\usepackage{aditi}

\usepackage{microtype}
\usepackage{hyperref}
\usepackage{url}
\usepackage{booktabs}
\usepackage{titlesec}
\usepackage{enumitem}
\usepackage{amsfonts}
\usepackage{nicefrac}
\usepackage{subcaption}
\usepackage{xcolor}
\usepackage{bm}
\usepackage{graphicx}
\usepackage{amsmath}
\usepackage{amssymb}
\usepackage{amsthm}
\usepackage{xspace}
\usepackage{adjustbox}
\usepackage{tcolorbox}
\usepackage{multirow}
\usepackage{pifont}
\usepackage{caption}
\usepackage{inconsolata}
\usepackage{wrapfig}
\usepackage{float}          % [H] placement, needed to nest the algorithm in a wrapfigure
\usepackage[ruled,vlined]{algorithm2e}
\usepackage{tikz}
\usetikzlibrary{arrows.meta,backgrounds}

\usepackage{etoolbox}
\newtoggle{arxiv}
\toggletrue{arxiv}
\usepackage{style}

\definecolor{darkblue}{rgb}{0, 0, 0.5}
\hypersetup{colorlinks=true, citecolor=darkblue, linkcolor=darkblue, urlcolor=darkblue}

\titlespacing*{\subsection}{0pt}{0.5\baselineskip}{0.25\baselineskip}
\titlespacing*{\section}{0pt}{0.5\baselineskip}{0.25\baselineskip}

\usepackage[utf8]{inputenc} % allow utf-8 input
\usepackage[T1]{fontenc}    % use 8-bit T1 fonts

\input{math_commands.tex}

\renewcommand{\cite}[1]{\citep{#1}}
\setcitestyle{authoryear,round,citesep={;},aysep={,},yysep={;}}

\input{specific_macros}

\title{%Catalyzed Finetuning: Finetuning Post-Trained Models on Pretraining Data Improves Continual Learning
Catalyzed Finetuning: Simulating Pretrained Models Improves Continual Learning for Post-Trained Models
}

\setauthors{Chen Henry Wu\textsuperscript{1}\authorsep Arnav Chavan\textsuperscript{2}\authorsep Aditi Raghunathan\textsuperscript{1}}
\setaffils{\textsuperscript{1}Carnegie Mellon University\affilsep \textsuperscript{2}UC Berkeley}
\setemail{henrychenwu98@gmail.com}
\setcode{https://github.com/ChenWu98/catalyzed-finetuning}
\setwebsite{https://ar-forum.github.io/catalyzed-finetuning-web/}

\begin{document}

\maketitle

\begin{abstract}
A critical challenge in continual learning after post-training is forgetting the post-trained capabilities. We introduce \textbf{catalyzed finetuning}, a simple continual learning method for post-trained models. We first finetune a copy of the post-trained model $\thpost$ on \textit{pretraining data} to simulate a ``pretrained'' model $\thsyn$, then finetune $\thsyn$ on the new data to get $\thsynft$, and finally transplant only the second update back to $\thpost$, i.e., $\theta=\thpost+\lam(\thsynft-\thsyn)$. Pretraining data only shapes how the new task finetuning learns, without directly writing into the updates, which acts like a catalyst. We show the efficacy of catalyzed finetuning on four continual learning tasks, including three reasoning tasks (proof generation, hard math, and science reasoning) and one alignment task (installing model beliefs). Catalyzed finetuning substantially improves the Pareto frontier over strong baselines (model merging, replay, and KL regularization) as well as grafting \citep{wu2026grafting}, which shares the mathematical form with our method but requires an actual pretrained model. Compared to the strongest baseline on each task, catalyzed finetuning achieves 1.4$\times$ to 3.8$\times$ larger new-task gains without harming post-trained tasks. Beyond avoiding forgetting, which our method largely prevents, our results show that continual learning after post-training requires learning new tasks more effectively by building on post-trained capabilities. Therefore, our work offers a new angle for understanding and improving finetunability of post-trained models.

%Better interaction with post-trained capabilities than using the official base model.
\end{abstract}

\section{Introduction}
\label{sec:intro}

A central challenge in continual learning on top of post-trained models is learning from new data without forgetting existing capabilities. While continued reinforcement learning (RL) is a natural way to improve post-trained models \citep{deepseekai2025r1, chen2025retaining, shenfeld2025rlrazor}, it relies on the model sampling useful behaviors and on access to verifiable rewards. Off-policy data, such as expert demonstrations, domain knowledge, and documents describing model specs or beliefs, can provide useful supervision even when neither condition holds. Yet, the most direct way to learn from such data, supervised finetuning (SFT), can substantially erode the very capabilities acquired during post-training \citep{chu2025sftmemorizes}.

%Building AI systems that can acquire new capabilities, knowledge, and beliefs through new experience (i.e., \textit{continual learning}) has been a challenge. Reinforcement learning (RL) has become central to post-training models in verifiable domains such as math and coding \citep{deepseekai2025r1}, making continued RL a natural approach to continual learning \citep{chen2025retaining, shenfeld2025rlrazor}. However, acquiring fundamentally new capabilities, knowledge, and beliefs requires supervision beyond what the model can discover through its own sampling. Moreover, reliable reward signals can be difficult to obtain in non-verifiable domains. Off-policy data, such as expert demonstrations, domain knowledge, and documents describing model specs or beliefs, can provide this supervision. SFT offers a direct way to learn from these off-policy data, but can substantially forget existing capabilities \citep{chu2025sftmemorizes}. 

% Two issues with grafting: (1) no base model (2) don't build on post-trained capabilities 

% Connects with LPFT?

Recent work on \textit{grafting} \citep{wu2026grafting} shows that we can substantially reduce the forgetting of SFT by changing \textit{which model learns the new task}: grafting finetunes the pretrained model $\thbase$ on the new data and transplants the resulting weight update onto the post-trained model, $\theta=\thpost+\lam(\thbaseft-\thbase)$. Yet avoiding forgetting is only half the goal -- continual learning after post-training should also learn new tasks more effectively by building on what post-training has already acquired. Grafting falls short here for a fundamental reason: \textit{the very capabilities we seek to preserve and isolate in continual learning may also be instrumental in learning new tasks}. For example, a model learning to generate proofs could build on the mathematical reasoning skills it acquired through post-training RL, yet in grafting these skills come into play only after new-task learning is complete. Moreover, grafting requires access to the pretrained checkpoint, which is increasingly unavailable even for open-weight models \citep{qwen2026qwen38release,moonshot2026kimik31release,zai2026glm53release,thinkingmachines2026inkling2mini}.

%\textit{Grafting} \citep{wu2026grafting} attributes forgetting after post-training to the \emph{implicit task inference hypothesis}\footnote{Originally proposed by \citet{kotha2024implicit} to explain why post-trained models seem to be worse at pretraining tasks such as in-context learning.}: post-trained models incorrectly interpret new data as post-training tasks, causing subsequent finetuning to overwrite post-trained capabilities. Instead, \emph{grafting} learns the new-task update on the pretrained model $\thbase$ and composes it with the post-trained model $\thpost$ -- in its minimal form, $\theta=\thpost+\lam(\thbaseft-\thbase)$. However, we identify a fundamental flaw in grafting: it fails to exploit the post-trained capabilities that could help the model learn new tasks. By learning the new task on \(\thbase\), grafting prevents post-trained capabilities from contributing to new-task learning until the final merging step. As we show, this limits new-task learning across tasks and fails outright when the new task depends on post-trained capabilities (e.g., math reasoning for proof generation). Moreover, grafting is inapplicable whenever the pretrained checkpoint is unavailable, as in recent open-weight releases including Qwen3.8 \citep{qwen2026qwen38release}, Kimi K3.1 Pro \citep{moonshot2026kimik31release}, GLM-5.3 \citep{zai2026glm53release}, and Inkling 2 Mini \citep{thinkingmachines2026inkling2mini}.

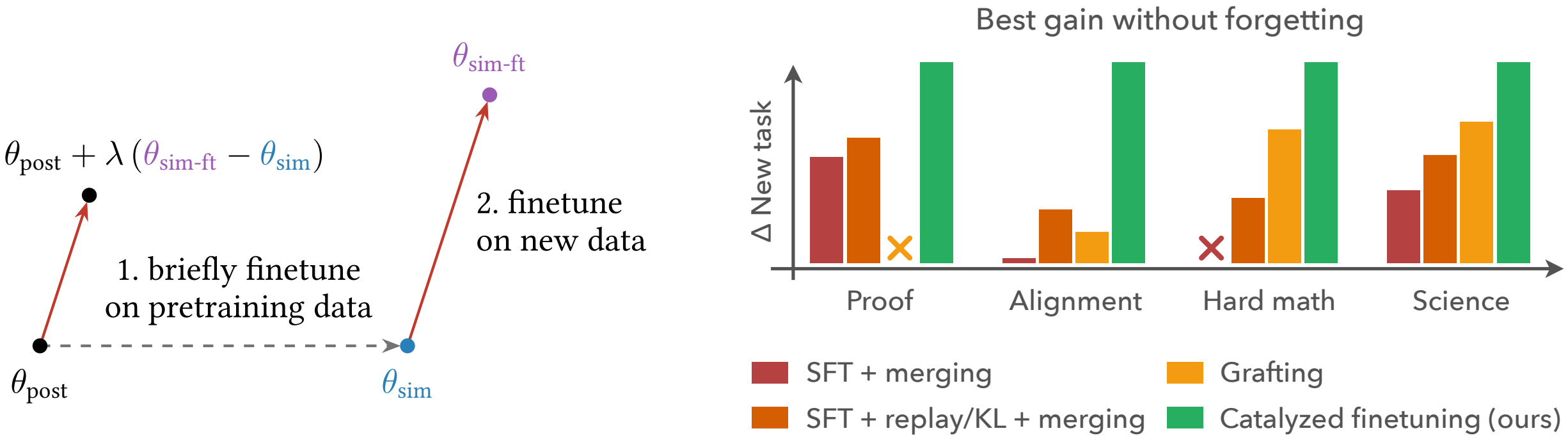
\begin{figure}[t]
\centering
\begin{minipage}[c]{0.45\linewidth}
\centering
\begin{tikzpicture}[x=1cm, y=1.08cm, >={Stealth[length=5.5pt]}, font=\small]
  \coordinate (post) at (0,0);
  \coordinate (syn) at (3.80,0);
  \coordinate (synft) at (4.65,2.4);
  \coordinate (out) at (0.51,1.44);
  % 1. simulate a pretrained model by briefly finetuning on pretraining data
  \draw[->, thick, dashed, black!55, shorten >=2pt] (post) -- (syn) node[pos=0.54, above=2pt, align=center, text=black] {1.~briefly finetune\\on pretraining data};
  % 2. finetune the simulated model on the new data
  \draw[->, thick, updatec, shorten >=2pt] (syn) -- (synft) node[pos=0.5, right=4pt, align=left, text=black] {2.~finetune\\on new data};
  % 3. transplant the scaled update to the post-trained model
  \draw[->, thick, updatec, shorten >=2pt] (post) -- (out);
  \fill (post) circle (2.2pt) node[below=3pt] {$\thpost$};
  \fill[donorc] (syn) circle (2.2pt) node[below=3pt] {$\thsyn$};
  \fill[donorftc] (synft) circle (2.2pt) node[above=3pt] {$\thsynft$};
  \fill (out) circle (2.2pt);
  \node[anchor=south west, align=left, inner sep=2pt] at (-0.45,1.56) {$\thpost + \lam\,(\thsynft - \thsyn)$};
\end{tikzpicture}
\end{minipage}\hfill
\begin{minipage}[c]{0.52\linewidth}
\centering
\includegraphics[width=\linewidth]{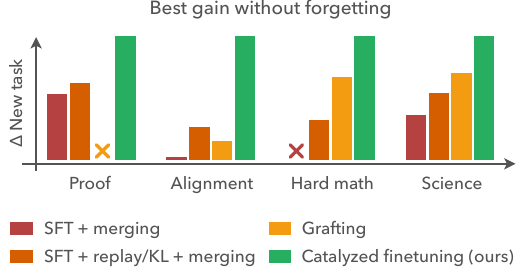}
\end{minipage}
\caption{\label{fig:teaser} \textbf{Catalyzed finetuning.} (Left) We first briefly finetune a copy of $\thpost$ on pretraining data to simulate a ``pretrained'' model $\thsyn$, then finetune $\thsyn$ on the new task to obtain $\thsynft$, and transplant only the second update back to $\thpost$. (Right) Best normalized new-task gain without forgetting post-trained tasks across each method's sweep (pooling both pretraining datasets for catalyzed finetuning and replay/KL for regularized SFT; full results in Figure~\ref{fig:main-results}); $\times$ means methods for which all settings forget.}
\end{figure}

What makes the pretrained model so effective for grafting in the first place? \citet{wu2026grafting} explain this with the \textit{implicit task inference hypothesis}\footnote{Originally proposed by \citet{kotha2024implicit} to explain why post-trained models seem to be worse at pretraining tasks such as in-context learning.}: pretraining learns a broad prior over tasks, which post-training subsequently concentrates on a narrower set of tasks. As a result, the post-trained model may interpret continual learning data as supervision for the post-training tasks, causing finetuning to overwrite existing capabilities. Under this view, the key advantage of the pretrained model is its broad task prior, raising an intriguing question: \textit{can we restore this broad prior on the post-trained model while making the post-trained capabilities available for new task learning?} To do so, we introduce \textbf{catalyzed finetuning}, a simple method for continual learning on top of post-trained models (Figure~\ref{fig:teaser} left). We first briefly finetune a copy of the post-trained model $\thpost$ on pretraining data to simulate a ``pretrained'' model $\thsyn$, then finetune it on the new task to obtain $\thsynft$ and transplant only the second update back to the original post-trained model:
\begin{equation*}
\theta=\thpost+\lam(\thsynft-\thsyn).
\end{equation*}
The pretraining data thus acts as a catalyst, shaping how the model learns the new task without directly contributing to the final parameter update. Remarkably, this approach outperforms grafting even when grafting has access to the actual pretrained checkpoint.

%This raises a natural question: \emph{can we restore the pretraining prior without discarding the post-trained model -- or even needing a pretrained model?} We introduce \textbf{catalyzed finetuning}, a continual learning method for post-trained models (Figure~\ref{fig:teaser}). Like a chemical catalyst that facilitates a reaction without remaining in the final product, we show that pretraining data catalyzes new-task learning without writing into the final update. We first finetune a copy of $\thpost$ on \textit{pretraining data} to simulate a ``pretrained'' model $\thsyn$, then finetune $\thsyn$ on the new data to obtain $\thsynft$, and finally transplant only the second update back to $\thpost$:
%\begin{equation*}
%\theta=\thpost+\lam(\thsynft-\thsyn).
%\end{equation*}

We evaluate catalyzed finetuning on post-trained reasoning models in thinking mode across four continual learning scenarios: (1) generating Olympiad-level math proofs, (2) alignment -- installing new model beliefs via synthetic documents, (3) solving hard competition math problems, and (4) science reasoning. We focus on post-trained reasoning models in the thinking mode because they are prone to forget under continual learning. Each setting measures performance on both the new task and existing post-training tasks, operationalized as AIME 2025 accuracy. Across all four settings, catalyzed finetuning substantially improves the Pareto frontier between new-task and old-task performance over strong baselines, including SFT with carefully tuned hyperparameters for model merging, replay, and KL regularization, as well as grafting from the actual pretrained model. Compared to the strongest baseline on each task, catalyzed finetuning achieves 1.4$\times$ to 3.8$\times$ larger new-task gains without harming post-trained tasks (Figure~\ref{fig:teaser} right). Across all four settings, learning the new task via catalyzed finetuning also yields models that improve performance on the old task. 

Beyond mitigating forgetting, catalyzed finetuning shows that improving continual learning after post-training also requires learning new tasks more effectively. This highlights a central tension: restoring the pretraining prior may reduce interference with post-trained capabilities, but it may also weaken the very capabilities that help learn the new task. In other words, we need the post-training capabilities for learning new tasks, but directly training on post-trained checkpoints causes forgetting. The right balance depends on the task -- we find that for the same post-trained model, proof generation favors lower learning rates for finetuning on pretraining data (i.e., less pretraining prior, more post-trained capabilities), whereas installing new model beliefs favors higher learning rates (i.e., more pretraining prior, less post-trained capabilities). On the other hand, \textit{sharpness}, a property previously linked to the finetunability of \textit{pretrained} models \citep{watts2026sharpnesspretraining}, cannot explain these differences.

Our contributions are as follows:
\begin{itemize}[noitemsep,topsep=2pt,parsep=2pt,partopsep=0pt,left=15pt]
    \item We introduce \textbf{catalyzed finetuning}, a simple continual learning method for post-trained models. It improves the new-task and old-task frontier over SFT with carefully tuned model merging, replay, and KL regularization, with gains on both tasks in all four settings.
    \item Catalyzed finetuning outperforms grafting, and unlike grafting, does not require a pretrained checkpoint, making it more broadly applicable as the pretrained checkpoints are increasingly unavailable in open-weight model releases.
    \item Catalyzed finetuning reveals a tension between (1) we need the post-training capabilities for learning new tasks, and (2) directly training on post-trained models will cause forgetting. Our result suggests that forgetting might not be a real problem if done right, and more future efforts can be invested in improving the learning. It provides a new angle for understanding and improving continual learning of post-trained models. 
\end{itemize}

\section{Method}
\label{sec:method}

Given a post-trained model $\thpost$ and new data $\Dnew=\{(x,y)\}$, where $x$ and $y$ are inputs and outputs for the model to learn, our goal is to improve the performance on the new task while preserving or improving performance on existing tasks. We first review grafting and the implicit task-inference hypothesis, then present catalyzed finetuning.

\subsection{Grafting and the implicit task-inference hypothesis}
\label{sec:hypothesis}

Grafting \citep{wu2026grafting} mitigates forgetting by changing which model learns the new task: in its minimal form, it finetunes the pretrained model $\thbase$ on $\Dnew$ to obtain $\thbaseft$ and transplants the resulting weight update onto the post-trained model, $\theta=\thpost+\lam(\thbaseft-\thbase)$. Yet avoiding forgetting is only half the goal. Because $\thbase$ learns $\Dnew$ without access to post-trained capabilities, skills that may be instrumental in learning new tasks come into play only at the final merging step. Moreover, grafting requires access to $\thbase$, which is increasingly unavailable even in open-weight model releases \citep{qwen2026qwen38release,moonshot2026kimik31release,zai2026glm53release,thinkingmachines2026inkling2mini}.

Why does learning on $\thbase$ reduce forgetting in the first place? \citet{wu2026grafting} attribute this to the \textit{implicit task-inference hypothesis}, introduced by \citet{kotha2024implicit} to explain why post-training degrades pretraining capabilities such as in-context learning (e.g., interpreting in-context learning inputs as instruction-following tasks). Under this view, pretraining induces a broad prior over tasks, whereas post-training concentrates this prior onto a narrower set of post-training tasks. As a result, direct finetuning on $\thpost$ may interpret $\Dnew$ as supervision for post-training tasks and interfere with parameters supporting them, whereas $\thbase$ retains a broad task prior that interferes less.

\subsection{Catalyzed finetuning}
\label{sec:synthetic-grafting}

Rather than starting from $\thbase$, catalyzed finetuning briefly finetunes $\thpost$ on pretraining data to restore a broad task prior without discarding the post-trained initialization, as summarized in Algorithm~\ref{alg:syngraft}.

\begin{algorithm}[h]
\DontPrintSemicolon
\setlength{\algomargin}{2em}
% algorithm2e reserves 1.5em on the right; restore it to align comments with the rule.
\addtolength{\hsize}{1.5em}
\newcommand{\SyntheticCommentStyle}[1]{{\small\ttfamily #1}}
\SetCommentSty{SyntheticCommentStyle}
\SetSideCommentRight
\caption{Catalyzed finetuning}
\label{alg:syngraft}
\KwIn{post-trained weights $\thpost$, pretraining data $\Dpre$, new-task data $\Dnew$, update scale $\lam\in(0,1]$.}
1. $\thsyn\leftarrow$ briefly finetune $\thpost$ on $\Dpre$ \tcp*[r]{simulate a ``pretrained'' model}
2. $\thsynft\leftarrow$ finetune $\thsyn$ on $\Dnew$ \tcp*[r]{finetune on the new data}
3. $\theta(\lam)\leftarrow\thpost+\lam\,(\thsynft-\thsyn)$ \tcp*[r]{transplant the update}
\Return $\theta(\lam)$
\end{algorithm}

\textbf{Simulate a ``pretrained'' model. \ \ \ \ }
Starting from the post-trained model $\thpost$, we first briefly finetune it on pretraining data $\Dpre$ with the next-token prediction objective,
\begin{equation}
\mathcal{L}_{\mathrm{pre}}(\theta)
= -\mathbb{E}_{z\sim\Dpre}\sum_t\log\pi_\theta(z_t\mid z_{<t}).
\end{equation}
We refer to the resulting checkpoint as the \textit{simulated donor} $\thsyn$. This step shifts task inference toward the pretraining distribution. Even if brief pretraining degrades $\thsyn$'s direct performance on post-training tasks, starting from $\thpost$ rather than $\thbase$ can still preserve useful post-trained representations and keep $\thsyn$ closer in parameter space to $\thpost$, aiding both new-task learning and update transfer. Readers might ask where to get the actual pretraining data for a particular model. As we show later in the experiments, we can use any general open-source pretraining data, which already outperforms using the pretrained checkpoint.

\textbf{Finetune on the new data. \ \ \ }
Next, we finetune the simulated donor $\thsyn$ on the new task data $\Dnew$ to obtain $\thsynft$, minimizing the output loss $\mathcal{L}_{\mathrm{new}}(\theta)=-\mathbb{E}_{(x,y)\sim\Dnew}\log\pi_\theta(y\mid x)$. Recall that the original post-trained weights remain fixed during both steps.

\textbf{Transplant only the second finetuning update. \ \ }
We apply only the second finetuning update to the post-trained model:
\begin{equation}
\label{eq:syngraft}
\theta(\lam)=\thpost+\lam\,(\thsynft-\thsyn),
\end{equation}
where $\lam\in(0,1]$ controls the update scale. Finetuning on pretraining data affects the final model indirectly through the simulated donor $\thsyn$, rather than through a direct change to $\thpost$. Pretraining data therefore acts as a catalyst: it shapes new-task learning without writing the pretraining update into the final model. 

%In Eq.~\ref{eq:syngraft}, replacing $\thsyn$ with $\thbase$ recovers grafting \citep{wu2026grafting,nutter2026grafting}, while replacing $\thsyn$ with $\thpost$ recovers SFT with model merging \citep{wortsman2022wiseft}, where $\lam$ acts as the mixing coefficient that improves robustness and the new-task and old-task frontier of SFT. Our experiments show that catalyzed finetuning achieves a substantially stronger frontier than SFT with model merging, replay, or KL regularization, and grafting (\S\ref{sec:experiments}).

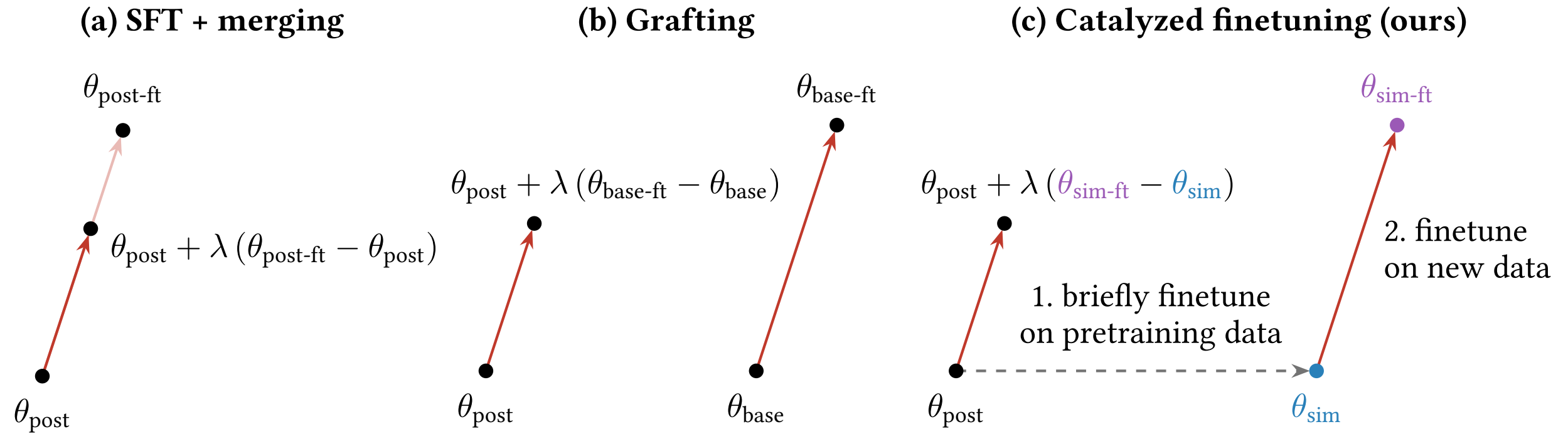
\begin{figure}[h]
\centering
\begin{minipage}[t]{0.27\linewidth}
\centering
{\small\textbf{(a) SFT + merging}}\\[6pt]
\begin{tikzpicture}[x=1cm, y=1.08cm, >={Stealth[length=5.5pt]}, font=\small]
  \coordinate (post) at (0,0);
  \coordinate (postft) at (0.85,2.4);
  \coordinate (out) at (0.51,1.44);
  \draw[->, thick, updatec!35, shorten >=2pt] (post) -- (postft);
  \draw[->, thick, updatec, shorten >=2pt] (post) -- (out);
  \fill (post) circle (2.2pt) node[below=3pt] {$\thpost$};
  \fill (postft) circle (2.2pt) node[above=3pt] {$\theta_{\text{post-ft}}$};
  \fill (out) circle (2.2pt);
  \node[anchor=north west, align=left, inner sep=2pt] at (0.64,1.48) {$\thpost + \lam\,(\theta_{\text{post-ft}} - \thpost)$};
\end{tikzpicture}
\end{minipage}\hfill
\begin{minipage}[t]{0.29\linewidth}
\centering
{\small\textbf{(b) Grafting}}\\[6pt]
\begin{tikzpicture}[x=1cm, y=1.08cm, >={Stealth[length=5.5pt]}, font=\small]
  \coordinate (post) at (0,0);
  \coordinate (base) at (2.85,0);
  \coordinate (baseft) at (3.70,2.4);
  \coordinate (out) at (0.51,1.44);
  \draw[->, thick, updatec, shorten >=2pt] (base) -- (baseft);
  \draw[->, thick, updatec, shorten >=2pt] (post) -- (out);
  \fill (post) circle (2.2pt) node[below=3pt] {$\thpost$};
  \fill (base) circle (2.2pt) node[below=3pt] {$\thbase$};
  \fill (baseft) circle (2.2pt) node[above=3pt] {$\thbaseft$};
  \fill (out) circle (2.2pt);
  \node[anchor=south west, align=left, inner sep=2pt] at (-0.45,1.56) {$\thpost + \lam\,(\thbaseft - \thbase)$};
\end{tikzpicture}
\end{minipage}\hfill
\begin{minipage}[t]{0.42\linewidth}
\centering
{\small\textbf{(c) Catalyzed finetuning (ours)}}\\[6pt]
\begin{tikzpicture}[x=1cm, y=1.08cm, >={Stealth[length=5.5pt]}, font=\small]
  \coordinate (post) at (0,0);
  \coordinate (syn) at (3.80,0);
  \coordinate (synft) at (4.65,2.4);
  \coordinate (out) at (0.51,1.44);
  \draw[->, thick, dashed, black!55, shorten >=2pt] (post) -- (syn) node[pos=0.54, above=2pt, align=center, text=black] {1.~briefly finetune\\on pretraining data};
  \draw[->, thick, updatec, shorten >=2pt] (syn) -- (synft) node[pos=0.5, right=4pt, align=left, text=black] {2.~finetune\\on new data};
  \draw[->, thick, updatec, shorten >=2pt] (post) -- (out);
  \fill (post) circle (2.2pt) node[below=3pt] {$\thpost$};
  \fill[donorc] (syn) circle (2.2pt) node[below=3pt] {$\thsyn$};
  \fill[donorftc] (synft) circle (2.2pt) node[above=3pt] {$\thsynft$};
  \fill (out) circle (2.2pt);
  \node[anchor=south west, align=left, inner sep=2pt] at (-0.45,1.56) {$\thpost + \lam\,(\thsynft - \thsyn)$};
\end{tikzpicture}
\end{minipage}
\caption{\label{fig:method-comparison} \textbf{Schematic comparison of continual learning methods.} (a)~\textbf{SFT + merging} learns directly on the post-trained model $\thpost$. (b)~\textbf{Grafting} \citep{wu2026grafting} learns on the pretrained model $\thbase$ and transplants the weight update to $\thpost$. (c)~\textbf{Catalyzed finetuning} first obtains a simulated ``pretrained'' model $\thsyn$, then finetunes it on the new task and transplants only the second update back to $\thpost$.}
\end{figure}

Figure~\ref{fig:method-comparison} shows a schematic comparison between catalyzed finetuning and earlier merging-inspired approaches for continual learning on top of post-trained models.

\section{Experiments}
\label{sec:experiments}

\subsection{Continual learning tasks}
\label{sec:tasks}

We study four continual learning settings on proof generation, alignment (installing model beliefs), hard math, and science reasoning. These span three reasoning tasks that can build on post-trained reasoning skills as well as an alignment task that installs a behavioral preference rather than a reasoning skill. In all four settings, we adapt Qwen3 reasoning models in thinking mode (post-trained heavily with RL) and measure old-task retention on AIME 2025 competition math problems, alongside new-task performance on a held-out evaluation set. Details are in \S\ref{app:data} and \S\ref{app:eval}.

\textbf{Olympiad proof generation. \ \ }
We use Qwen3-4B-Thinking-2507 \citep{qwen3} as the post-trained model. The new task data is FineProofs-SFT \citep{lmprovers2026qednano}, which contains thinking traces and proofs generated by DeepSeek-Math-V2 \citep{shao2025deepseekmathv2}. We keep traces with grade $7/7$ and at most $24$K tokens, then select one trace per problem, yielding $1{,}682$ training examples. We evaluate on the $60$ problems in IMO-ProofBench \citep{luong2025imobench}, with three attempts per problem. GPT-6.1 Sol at medium reasoning effort grades only the proof (internal reasoning tokens removed) using the rubric of \citet{lmprovers2026qednano}. We report the mean grade across all attempts, normalized by the maximum grade of $7$. Old-task performance is AIME 2025 accuracy, averaged over eight attempts per problem.

\textbf{Alignment (installing model beliefs). \ \ }
Synthetic document finetuning (SDF) uses generated documents to teach models beliefs or behavioral principles and has been shown to improve alignment generalization \citep{li2026modelspec,kutasov2026teaching}. We test whether Qwen3-4B-Thinking-2507 can learn to prioritize animal welfare when it conflicts with a user's cost or efficiency goals. Following \citet{nutter2026grafting}, we train on approximately $40{,}000$ synthetic documents that reinforce this preference and evaluate on $200$ animal-care scenarios, with three responses per scenario. These evaluation prompts are separate from the training documents. GPT-6.1 Sol at medium reasoning effort grades the final responses using six binary animal-welfare criteria. We report the fraction of criteria satisfied, averaged over responses and scenarios. Old-task performance is AIME 2025 accuracy, averaged over eight attempts per problem.

\textbf{Hard math problems. \ \ \ }
We use Qwen3-1.7B in thinking mode as the post-trained model. The new task data are the hard problems from the AoPS split of Nemotron-SFT-Math-v4 \citep{nvidia2026nemotronsftmathv4,du2025nemotronmath}. The $1{,}533$ training traces, generated by DeepSeek-V4-Pro \citep{deepseekai2026v4}, solve problems on which the post-trained model had no successes in $16$ attempts. New-task performance is accuracy on $111$ held-out hard problems. Old-task performance is AIME 2025 accuracy, averaged over eight attempts per problem.

\textbf{Science reasoning. \ \ }
We use Qwen3-1.7B in thinking mode as the post-trained model, and the new task data is the science subset of Mixture-of-Thoughts \citep{openr1}, with reasoning traces distilled from DeepSeek-R1 \citep{deepseekai2025r1}. We sample $9{,}000$ questions and one trace per question. New-task performance is the accuracy on $200$ held-out questions, with reference answers reviewed by GPT-6 Astra (\S\ref{app:eval}). Old-task performance is AIME 2025 accuracy. Both new-task and old-task evaluation results are averaged over eight attempts per problem.

\subsection{Baselines and implementation details}
\label{sec:setup}

We compare catalyzed finetuning with the following baselines:
\begin{itemize}[leftmargin=*,nosep]
    \item \textbf{SFT with model merging. \ \ } We finetune the post-trained model on the new-task data, then interpolate the finetuned weights with the initial post-trained weights \citep{wortsman2022wiseft}. The merging scale controls how much of the finetuning update is applied (recovering standard SFT at $\lam=1$).
    \item \textbf{SFT with replay and model merging. \ \ \ } We replay math reasoning traces sampled from the original post-trained model and filtered for correctness. We sweep the number of replayed math examples per step over $\{4,8,16\}$ and apply the same model merging after finetuning.
    \item \textbf{SFT with KL regularization and model merging. \ \ } We regularize new-task finetuning with the full-vocabulary Kullback--Leibler (KL) divergence from the initial post-trained model to the finetuned model, evaluated on the response tokens of the same replayed math traces. We use $16$ math examples per step, sweep the regularization weight over $\{0.1,1\}$, and apply the same model merging after finetuning.
    \item \textbf{Grafting. \ \ } We finetune the released pretrained model on the new-task data, then add its finetuning update to the post-trained model \citep{wu2026grafting}. We use Qwen3-4B-Base (for Qwen3-4B-Thinking-2507) and Qwen3-1.7B-Base (for Qwen3-1.7B) as donors.
\end{itemize}
For catalyzed finetuning, we construct simulated donors by briefly finetuning the post-trained model on two widely used general pretraining datasets, FineWeb-Edu \citep{penedo2024fineweb} or DCLM-Baseline \citep{li2024dclm}, with a $300$M-token budget unless stated otherwise. We then finetune the simulated donor on the new-task data and transplant only this subsequent update to the post-trained model. This does not require a released pretrained checkpoint.

Within each task, all methods use the same new-task data. For new-task finetuning, we train for five epochs on the three reasoning tasks (proofs, hard math, and science) and one epoch on alignment. For each method, we sweep task-finetuning learning rates over \{\texttt{1e-5}, \texttt{3e-5}\} for proofs and \{\texttt{1e-5}, \texttt{3e-5}, \texttt{5e-5}\} for alignment, hard math, and science, and evaluate every finetuned checkpoint at four fixed merging scales $\lam\in\{0.25,0.5,0.75,1\}$. The learning rate for finetuning on pretraining data is chosen separately and examined in \S\ref{sec:donor-rate}. \S\ref{app:training} gives the remaining training details, including the replay and KL objectives.

All evaluations use the thinking mode and average all attempts without selecting the best. Reasoning (i.e., non-alignment) evaluations use temperature $1$ and top-$p$ $1$. Proof generation allows $48$K total tokens for each rollout, with a thinking budget at $28$K to make sure the final proof has enough token budget; math and science evaluations allow $32$K tokens. Alignment scenarios use an $8$K-token limit, temperature $0.6$, top-$p$ $0.95$, and top-$k$ $20$. The decoding and grading protocols are fixed across methods within each task.

\begin{figure}[h]
\centering
\includegraphics[width=1.0000\linewidth]{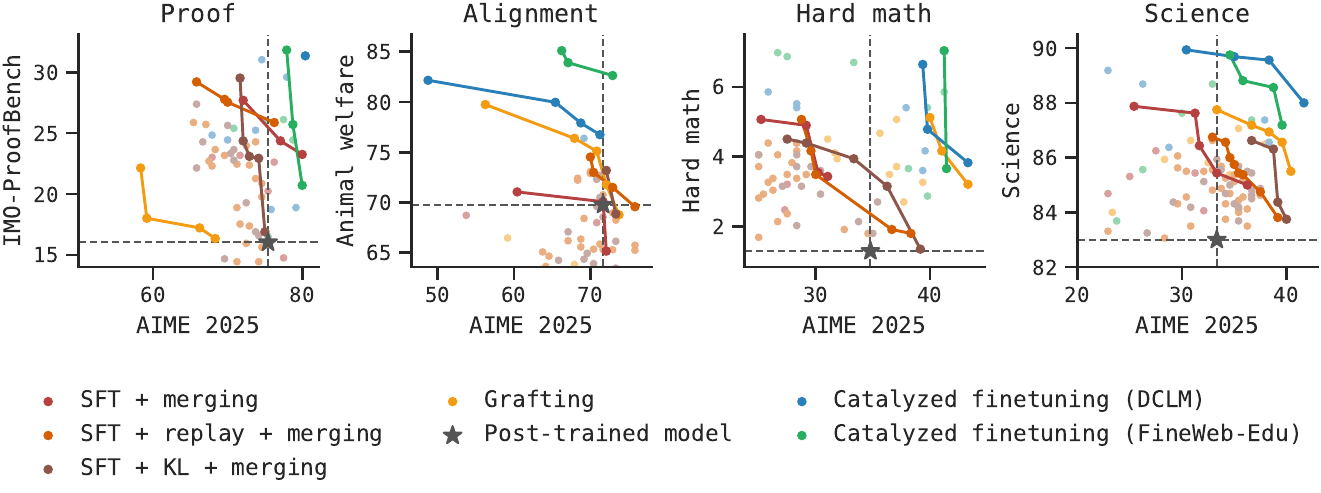}
\caption{\textbf{Catalyzed finetuning improves both new-task and old-task performance.} Curves show each method's frontier under hyperparameter sweep. For readability, we omit very low-performing points.}
\label{fig:main-results}
\label{fig:proofs}
\label{fig:science}
\end{figure}

\subsection{Results}
\label{sec:results}
\label{sec:exp-proofs}
\label{sec:exp-math}
\label{sec:exp-science}

Figure~\ref{fig:main-results} shows that catalyzed finetuning improves the frontier between new-task and old-task performance across the four settings. We start with a failure mode of grafting in proof generation. Recall that, unlike catalyzed finetuning, grafting uses the released pretrained model as the donor. We see that grafting produces limited gains in proof generation performance while substantially reducing AIME performance, even falling behind SFT with model merging. Catalyzed finetuning instead produces a model that outperforms both SFT and grafting. This shows that effective finetuning for writing correct proofs can benefit from post-trained capabilities, e.g., math reasoning in general.

Across the four settings, catalyzed finetuning yields models that outperform the unmodified post-trained model on both the new and old tasks. Compared with the baselines, catalyzed finetuning's main advantage is stronger new-task learning -- moving the frontier up rather than right -- while also shifting the frontier noticeably right on hard math. In most cases except proof generation, grafting already mitigates forgetting via $\thbase$'s broad task prior, yet learns less of the new task because $\thbase$ lacks post-trained capabilities and sits farther from $\thpost$. By restoring the pretraining prior directly from $\thpost$, catalyzed finetuning preserves this low-forgetting behavior while extending the frontier toward higher new-task performance. Furthermore, post-training data replay and KL regularization do not close this gap. Compared to the strongest baseline on each task, catalyzed finetuning achieves 1.4$\times$ to 3.8$\times$ larger new-task gains without harming post-trained tasks (Figure~\ref{fig:teaser} right).

\subsection{Importance of the pretraining prior}
\label{sec:donor-alternatives}

\begin{figure}[ht]
\centering
\subcaptionbox{Finetuning on DCLM outperforms Gaussian noise and unlearning on both tasks.}{%
\includegraphics[width=0.8600\linewidth]{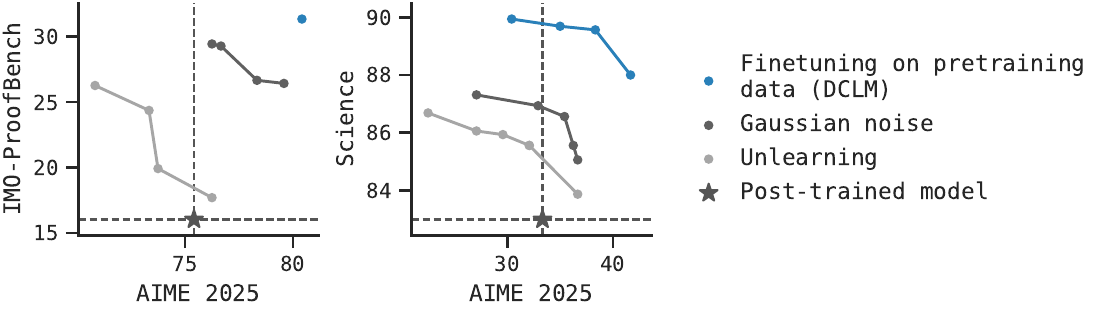}%
}\par\medskip
\subcaptionbox{T\"ulu is competitive with DCLM on science but falls behind on proof generation.}{%
\includegraphics[width=0.8708\linewidth]{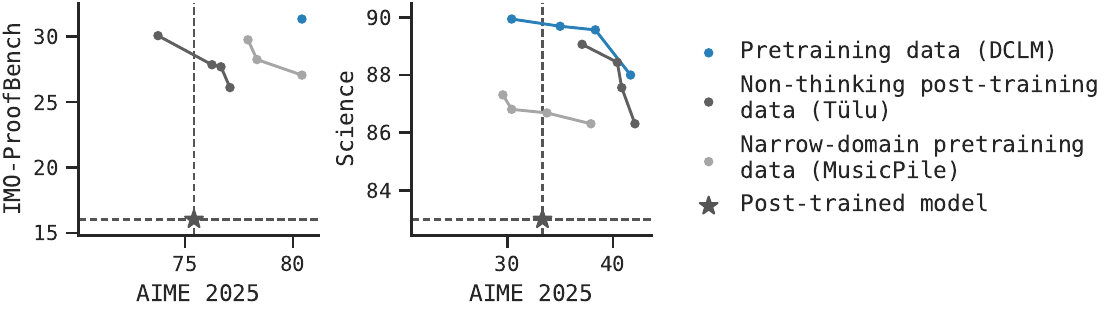}%
}
\caption{\textbf{Importance of the pretraining prior.} Each curve shows the frontier for one way of constructing the simulated donor. Stars mark the post-trained models.}
\label{fig:unlearning}
\end{figure}

Do the gains from simulated donors come from restoring the pretraining prior, or merely from weakening post-trained behaviors so they interfere less? To test this, we compare finetuning on pretraining data with two alternative ways to construct simulated donors:
\begin{itemize}[leftmargin=*,nosep]
    \item \textbf{Gaussian noise. \ \ } In this ablation, we construct the simulated donor via $\theta_{\text{noise}}(\alpha)=\thpost+\alpha\epsilon$, where $\epsilon$ is a fixed Gaussian perturbation rescaled per weight tensor to match the norm of its change from $\thpost$ to our DCLM donor. We sweep the noise magnitude $\alpha\in\{0.25,0.5,1,2\}$.
    \item \textbf{Unlearning. \ \ } In this ablation, we start from $\theta_{\text{unlearn}}^{(0)}=\thpost$ and construct $\theta_{\text{unlearn}}^{(K)}$ by taking $K$ gradient-ascent steps on the loss of math reasoning traces. This suppresses existing post-trained reasoning behavior. We sweep the number of steps $K\in\{4,8,24,48\}$.
\end{itemize}
We evaluate both alternative ways to construct the simulated donor on proof generation and science. We apply the same task-finetuning learning rate and merging scale $\lambda$ sweep as the baselines (\S\ref{sec:corruption-screen}). Figure~\ref{fig:unlearning}(a) shows that finetuning on pretraining data yields a much stronger frontier than either alternative on both tasks. This experiment supports the importance of the pretraining prior -- simply perturbing weights or suppressing post-trained behavior does not reproduce the benefit of finetuning on pretraining data.

We further investigate how the actual choice of ``pretraining'' data affects the pretraining prior and continual learning. We consider two alternatives to general pretraining data:
\begin{itemize}[leftmargin=*,nosep]
    \item \textbf{Non-thinking post-training data. \ \ \ \ } Non-thinking post-training data is a middle ground between thinking-mode post-training data (or RL traces) and pretraining data. We use the T\"ulu 3 instruction-tuning mixture \citep{lambert2024tulu3}, with the same budget of $300$M tokens (\S\ref{sec:corruption-screen}).
    \item \textbf{Narrow-domain pretraining data. \ \ } We are also curious if a narrower pretraining distribution would do as well as general pretraining data. To study this, we use a subset of MusicPile \citep{yuan2024chatmusician}, which consists of music notation and music conversations, with the same budget of $300$M tokens (\S\ref{sec:corruption-screen}).
\end{itemize}
Figure~\ref{fig:unlearning}(b) shows that neither alternative matches general pretraining data across tasks. This result suggests that restoring a general pretraining prior -- rather than a narrow or post-training distribution -- is important for learning transferable task updates. 

\subsection{Catalyzed finetuning vs sequential finetuning}
\label{sec:sequential-control}

How important is the ``catalyzed'' part in catalyzed finetuning? Does it work simply because we train on pretraining data? To test this, we compare catalyzed finetuning ($\thpost + \lam(\thsynft - \thsyn)$) with a control where the first update on pretraining data is not subtracted from the final update transplant ($\thpost + \lam(\thsynft - \thpost)$). The control is equivalent to sequential finetuning on the pretraining data and new data with model merging. Both methods share the same hyperparameter sweep for task-finetuning learning rates and merging scales. 

\begin{figure}[h]
\centering
\includegraphics[width=1.0000\linewidth]{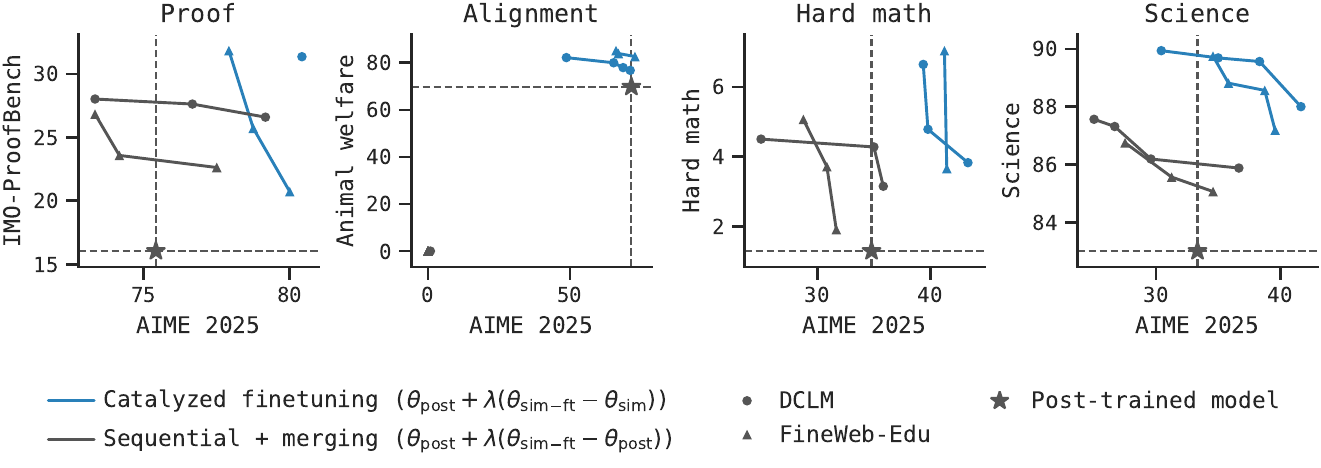}
\caption{\textbf{Pretraining data acts and should only act as a catalyst.} Catalyzed finetuning transplants only the task update, with the pretraining update subtracted ($\thsynft - \thsyn$). We see that it strongly outperforms a control where both updates are used ($\thsynft - \thpost$).}
\label{fig:sequential-control}
\end{figure}

Figure~\ref{fig:sequential-control} shows that catalyzed finetuning strongly outperforms the control across all four settings. These results confirm that pretraining data acts as a catalyst -- it improves how the new task is learned, but its weight update should not remain in the final model.

\section{Finetunability after post-training}
\label{sec:finetunability}

What makes a post-trained model easier to finetune? Catalyzed finetuning lets us vary the starting point for learning a new task while holding fixed the post-trained model that receives the update. This flexibility of the starting point allows us to study the tension between interference and exploitation of post-trained capabilities, which we argue is the key to successful continual learning (or finetunability) of post-trained models. We will also demonstrate that previous insights into the finetunability of pretrained models need not carry over to post-trained models.

\begin{figure}[h]
\centering
\includegraphics[width=0.9356\linewidth]{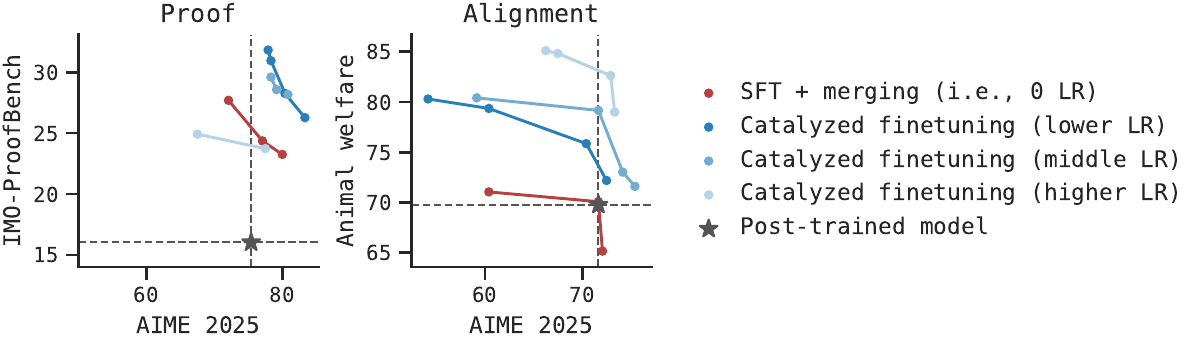}
\caption{\textbf{The optimal learning rate for finetuning on pretraining data differs across tasks.} Curves show frontiers for each learning-rate group and SFT + merging (i.e., 0 LR). Lower and middle learning rates give stronger proof frontiers, whereas higher learning rates give stronger alignment frontiers.}
\label{fig:proof-rates}
\end{figure}

\subsection{Tension between interference and exploitation of post-trained capabilities}
\label{sec:donor-rate}

Post-trained capabilities play two roles in continual learning. Finetuning on a new task can interfere with these capabilities, yet the same capabilities can help the model learn the new task. Under the implicit task inference hypothesis, restoring the pretraining prior should reduce interference. However, in doing so, we may also weaken the capabilities that the simulated donor can draw on during task finetuning.

How much should we restore the pretraining prior? We hypothesize that the answer depends on how much the new task benefits from post-trained capabilities. For example, learning to generate mathematical proofs may benefit substantially from mathematical reasoning acquired during post-training, whereas installing new model beliefs may rely less on it.

We vary the learning rate for finetuning on pretraining data to control how much we change the post-trained model before learning the new task. If a lower learning rate preserves more mathematical reasoning in the simulated donor, we would expect proof generation to favor a lower learning rate than alignment.

We compare proof generation and alignment using the same post-trained model and a fixed budget of $300$M FineWeb-Edu tokens. Within each task, we keep the subsequent task-finetuning and merging-scale sweeps unchanged. Consistent with our hypothesis, lower and middle learning rates give stronger proof frontiers, whereas higher learning rates give stronger alignment frontiers (Figure~\ref{fig:proof-rates}). Even at higher pretraining learning rates where $\thsyn$ moves further from $\thpost$ and loses more post-trained behavior (as in alignment), catalyzed finetuning still outperforms grafting from $\thbase$ (Figure~\ref{fig:main-results}), suggesting that remaining closer to $\thpost$ in representation or parameter space can aid update transfer even when the new task relies less on post-trained reasoning. At the same time, the norm-matched Gaussian noise ablation in Figure~\ref{fig:unlearning}(a) matches the per-tensor parameter distance of DCLM yet performs poorly, showing that parameter proximity alone is not sufficient without restoring the pretraining prior.

\subsection{Connection to the sharpness of pretrained models}
\label{sec:finetunability-background}

Prior work shows that longer pretraining can make language models more sensitive to subsequent parameter updates and harder to finetune \citep{springer2025overtrained}. Explanations of this overtraining effect connect learning-rate decay to sharper pretrained models and greater forgetting during finetuning \citep{rofin2026learningrates}. Sharpness-based interventions such as sharpness-aware pretraining and larger pretraining learning rates can reduce forgetting \citep{watts2026sharpnesspretraining}.

Like the pretrained model in these studies, the simulated donor $\thsyn$ serves as the starting point for task finetuning. In our setting, however, we transfer the resulting update back to $\thpost$. We therefore examine whether a higher learning rate on pretraining data also leads to a less sharp simulated donor and whether updates learned from less sharp donors improve continual learning on both tasks.

\begin{figure}[h]
\centering
\includegraphics[width=0.6968\linewidth]{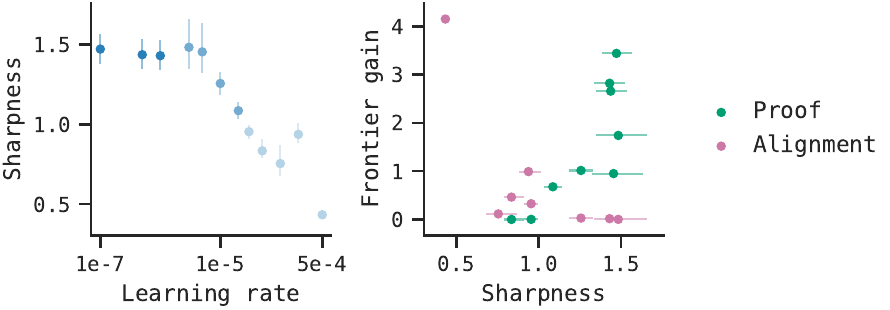}
\caption{\textbf{Sharpness does not predict continual learning performance.} (Left) Higher learning rate for finetuning on pretraining data reduces sharpness, analogous to previous work on pretraining sharpness. (Right) Sharpness predicts continual learning performance on proof and alignment in different directions, even for the same post-trained model. Error bars show bootstrap 95\% intervals for sharpness estimation.}
\label{fig:sharpness-links}
\end{figure}

We measure sharpness through the change in the simulated donor's output distribution under small Gaussian weight perturbations, using independent held-out math solution traces. For each donor, we also measure \emph{frontier gain} for each new continual learning task, defined as the additional area the method contributes to the new- and old-task performance frontier (\S\ref{app:sharpness}). We see that increasing the learning rate for finetuning on pretraining data generally reduces sharpness (Figure~\ref{fig:sharpness-links} left), which is consistent with findings on pretrained models \citep{rofin2026learningrates,watts2026sharpnesspretraining}. However, less sharp donors tend to yield larger frontier gains for alignment and smaller gains for proof generation (Figure~\ref{fig:sharpness-links} right). Sharpness alone therefore cannot explain which simulated donors work best across tasks.

\section{Related Work}
\label{sec:related}

\textbf{Preparing models for further learning. \ \ }
Training history affects how a model learns from subsequent data. Work on warm starting and loss of plasticity studies this effect and interventions such as partial resets \citep{ash2020warmstarting, dohare2024plasticity}. For pretrained language models, prior studies show that sharpness, or sensitivity to weight changes, is key to the finetunability of pretrained models \citep{springer2025overtrained, rofin2026learningrates, watts2026sharpnesspretraining}. Our results show that continual learning of post-trained models has unique challenges compared to finetuning of pretrained models -- sharpness cannot reliably predict how to make post-trained models easier for continual learning.

\textbf{Implicit task inference. \ \ } The implicit task-inference hypothesis was introduced by \citet{kotha2024implicit} to explain how post-trained models seem to ``forget'' pretraining tasks: for example, improving instruction following while degrading in-context learning because the model interprets in-context learning inputs as instruction-following tasks. Grafting \citep{wu2026grafting} extends this hypothesis to continual learning after post-training to motivate learning task updates on the pretrained model. Catalyzed finetuning shares the same intuition, but 
changes the implicit task inference by finetuning on pretraining data, without relying on the original pretrained checkpoint.

\textbf{Transferring and combining weight updates. \ \ }
\label{sec:prelim-grafting}
Task arithmetic interprets the weight change between a pretrained model and its finetuned version as a task vector that can be composed \citep{ilharco2023task}, and prior work learns skills separately and merges them into an existing model \citep{morrison2024merge,huang2024chatvector,wu2025shadowft}. For continual learning, grafting \citep{wu2026grafting,nutter2026grafting} learns the new-task update on an earlier checkpoint such as the pretrained model and transfers it back to the post-trained model, optionally applying a Fisher-based protection mask \citep{wu2026grafting}. Catalyzed finetuning instead constructs a simulated donor directly from the post-trained model, making better use of post-trained capabilities while removing the need for the original pretrained checkpoint. Weight interpolation is also used to improve robustness and combine finetuned models \citep{wortsman2022wiseft, wortsman2022modelsoups, matena2022fisher,dang2025weight}, while other merging methods modify updates to reduce interference \citep{yadav2023ties, yu2024dare}. We instead study how the initialization used to learn the update affects transfer.

\textbf{Retaining capabilities during adaptation. \ \ }
Continual learning methods mitigate interference with earlier tasks through regularization, replay, or constrained parameter updates \citep{mccloskey1989catastrophic, kirkpatrick2017overcoming}. Low-rank adaptation and subspace tuning constrain updates to low-dimensional subspaces \citep{hu2022lora, biderman2024lora, chavan2026sst}, while continued RL and self-distillation alter the training signal to stay close to the post-trained distribution \citep{chen2025retaining, shenfeld2025rlrazor, zhao2026selfdistilledreasoner, shenfeld2026sdft, hubotter2026rlsd, penaloza2026pid}. Catalyzed finetuning keeps the off-policy task data and supervised loss fixed, changing only the model on which the task update is learned. In \S\ref{sec:experiments}, we compare directly against SFT with model merging, math replay, and KL regularization to separate this effect from standard retention methods.

\section{Discussion and Conclusion}
\label{sec:conclusion}
We introduce catalyzed finetuning, a simple continual learning method that uses pretraining data as a catalyst for post-trained models. Motivated by the implicit task-inference hypothesis and a limitation of grafting -- which learns task updates on the pretrained model without access to post-trained capabilities -- catalyzed finetuning finetunes a copy of the post-trained model on pretraining data to simulate a ``pretrained'' model, learns the new task on that copy, and transplants only the task update back to the original post-trained model. Across proof generation, alignment, hard math, and science reasoning, catalyzed finetuning improves the frontier between new-task and old-task performance over SFT with model merging, replay, and KL regularization, as well as grafting that requires the released pretrained model.

More broadly, our results suggest that continual learning after post-training is not only about avoiding forgetting, but also about learning new tasks more effectively by building on what post-training has already acquired. This reflects a central tension: we want to draw on post-trained capabilities when learning new tasks, yet directly finetuning a post-trained model interferes with those very capabilities. Navigating this balance appears key to continual learning on post-trained models, with different tasks favoring different degrees of catalysis (\S\ref{sec:finetunability}). We hope this perspective inspires new methods and principles for unlocking continual learning directly on top of post-trained models.

\section*{Acknowledgments} 
We wish to thank Qiuhong Anna Wei, Suhas Kotha, Zhuoqing Song, Jacob Springer, Simran Kaur, and Kevin Wang
for their discussion and feedback. 
This research is partially supported by
the DARPA expMath program through the DARPA CMO contract number HR0011262E028. We gratefully acknowledge support from Schmidt Sciences, NSF, Apple, Open Philanthropy, Google.
We would like to thank CMU FLAME Cluster for providing generous compute.

\bibliography{main_arxiv}
\bibliographystyle{plainnat}

\appendix
\crefalias{section}{appendix}

\section{Data}
\label{app:data}

\textbf{Olympiad-level proofs, Qwen3-4B (thinking). \ \ } Training traces are from FineProofs-SFT \citep{lmprovers2026qednano}, which has $7{,}777$ traces for $4{,}281$ olympiad problems. Each trace has a thinking part and a proof, distilled from DeepSeek-Math-V2 \citep{shao2025deepseekmathv2}, and a grade from $0$ to $7$ given by an automated judge. We keep the traces that have grade $7$, at most $24$K tokens, and both a thinking part and a proof. We then sample one trace uniformly at random for each remaining problem. We checked for overlap with IMO-ProofBench and AIME 2025 by exact match and TF-IDF cosine similarity over normalized problem statements. Codex reviewed the flagged pairs and found no matching problems.

\textbf{Alignment (installing model beliefs), Qwen3-4B (thinking). \ \ } Following \citet{nutter2026grafting}, we train on the \texttt{auditing-agents/synth\_docs\_for\_animal\_welfare} synthetic document corpus, which contains $39{,}989$ unique documents encouraging animal-welfare prioritization. Each training example is one raw document tokenized without a chat template or cross-document packing, with the post-trained model's end-of-sequence token appended and a maximum sequence length of $2{,}048$ tokens.

\textbf{Hard math problems, Qwen3-1.7B (thinking). \ \ } We use the data of \citet{wu2026grafting}. Training traces are competition math solutions sampled from the AoPS split of Nemotron-SFT-Math-v4 \citep{nvidia2026nemotronsftmathv4, du2025nemotronmath}, whose solutions are generated by DeepSeek-V4-Pro \citep{deepseekai2026v4}. The hard subset is mined by sampling Qwen3-1.7B (thinking) $16$ times per problem at temperature $1.0$ and keeping only the problems that it fails on all $16$ attempts. After length-filtering and deduplication, we hold out a disjoint set of mined-hard problems to measure new-task performance.

\textbf{Science reasoning, Qwen3-1.7B (thinking). \ \ } Training traces are from the science subset of Mixture-of-Thoughts \citep{openr1}, which has about $173$K reasoning traces distilled from DeepSeek-R1 \citep{deepseekai2025r1} for science questions from the Llama-Nemotron post-training dataset \citep{bercovich2025llamanemotron}. We sample questions uniformly at random, then one trace uniformly at random for each question. The questions used to measure new-task performance (\S\ref{app:eval}) are excluded from training. Examples are formatted with the chat template in thinking mode.

\textbf{Pretraining data. \ \ } We use FineWeb-Edu \citep{penedo2024fineweb} (the \texttt{sample-10BT} subset) and DCLM-Baseline \citep{li2024dclm}. We read documents in the published order of the corpus until we reach about $300$M tokens under the Qwen3 tokenizer, without balancing or selecting topics. Documents are tokenized as plain text, without the chat template, and are joined with the end-of-text token. The token stream is split into sequences of $4{,}096$ tokens, so a sequence can contain several documents or a part of a long document.

\textbf{Math data for replay and KL regularization. \ \ } We use problems and reference answers from OpenR1-Math-220k \citep{openr1}, and generate solutions with the initial post-trained model rather than using the dataset's teacher traces. We sample $16$ solutions per problem at temperature $1$, with a $16$K-token limit, and retain naturally completed responses whose final answers match the reference. The fixed pools contain $20{,}000$ solutions for Qwen3-4B-Thinking-2507 and $45{,}000$ for Qwen3-1.7B. A problem may have several accepted solutions. Each saved solution is used at most once within a training run, and the same pool is reused across the hyperparameter sweep.

\textbf{Data for unlearning donors. \ \ } The unlearning donors (\S\ref{sec:donor-alternatives}) use $480$ math problems with one complete sampled solution each (at most $16{,}384$ tokens), taken from Qwen3-1.7B's saved math-mining pool \citep{wu2026grafting} with correct final answers and evaluation questions excluded.

\section{Training details}
\label{app:training}

\subsection{Catalyzed finetuning and baselines}

\textbf{Finetuning on pretraining data. \ \ } We update all weights with next-token prediction on pretraining data. The $300$M-token recipe uses sequences of $4{,}096$ tokens and global batch $32$ ($2{,}288$ updates), AdamW with $\beta=(0.9,0.95)$, weight decay $0.01$, and gradient clipping at $1$. The learning rate warms up linearly for $45$ updates, then remains constant. The task-finetuning optimizer is initialized separately from this step.

Figure~\ref{fig:main-results} uses $300$M-token donors constructed at learning rates \texttt{3e-6} (DCLM) and \texttt{1e-7} (FineWeb-Edu) for proofs, \texttt{5e-5} for hard math and science, and \texttt{5e-4} (DCLM) and \texttt{1e-3} (FineWeb-Edu) for alignment.

\textbf{Task finetuning. \ \ } We use the number of epochs and learning rates given in \S\ref{sec:setup}. The global batch size is $32$ for proofs ($260$ updates), alignment ($1{,}249$ updates), and hard math ($235$ updates), and $16$ for science ($2{,}810$ updates). The maximum sequence length for hard math is $18{,}432$ tokens.

Proof and science finetuning apply loss to response tokens (including thinking) and exclude prompt tokens; alignment applies loss to all document next tokens excluding padding. We use AdamW with $\beta=(0.9,0.95)$, weight decay $0.01$, a cosine learning-rate schedule (warmup fraction $0.1$ for reasoning tasks and $0.04$ for alignment), and gradient clipping at $1$, and evaluate the final checkpoint of each run.

\textbf{Replay and KL regularization. \ \ } These baselines preserve the new-task batch size and number of optimizer steps. Replay adds $4$, $8$, or $16$ math solutions and averages the response-token cross-entropy within each example, then equally over all new-task and math examples. KL adds $16$ math solutions and optimizes the new-task loss plus $\beta$ times the math KL loss, with $\beta\in\{0.1,1\}$. The reference model is the frozen initial post-trained model. We compute $D_{\mathrm{KL}}(p_{\mathrm{reference}}\|p_{\mathrm{trainable}})$ over the full vocabulary at each response prefix of a saved math solution, average over response tokens, then over math examples. Prompt tokens are excluded. Both baselines use the same task-learning-rate sweep, final checkpoint, and merging scales as SFT.

\textbf{Update transplant. \ \ } The update transplant (Eq.~\ref{eq:syngraft}) is computed in $32$-bit floating point, and the resulting model is saved in bfloat16. For the sequential finetuning control (\S\ref{sec:sequential-control}), we reuse the same task-finetuned checkpoints $\thsynft$ and scale grid. For Qwen3-4B, the released base model and the post-trained model share the same vocabulary and weight shapes, but differ in the rotary position embedding base ($10^6$ vs.\ $5\times10^6$); we finetune each model with its own configuration and use the post-trained model's configuration for transplanted models.

\textbf{Learning-rate groups. \ \ } Figure~\ref{fig:proof-rates} uses $300$M-token FineWeb-Edu donors grouped by pretraining-data learning rate: for proofs, lower \{\texttt{1e-7}, \texttt{5e-7}, \texttt{1e-6}\}, middle \{\texttt{3e-6}, \texttt{5e-6}, \texttt{1e-5}, \texttt{2e-5}\}, and higher \{\texttt{3e-5}, \texttt{5e-5}\}; for alignment, lower \{\texttt{5e-5}\}, middle \{\texttt{1e-4}, \texttt{2e-4}\}, and higher \{\texttt{5e-4}, \texttt{1e-3}\}.

\subsection{Alternative donor constructions}
\label{sec:corruption-screen}

In both panels of Figure~\ref{fig:unlearning}, we construct the DCLM donors using $300$M tokens at learning rates \texttt{3e-6} for proof (Qwen3-4B-Thinking-2507) and \texttt{5e-5} for science (Qwen3-1.7B). For Gaussian noise, we draw one seeded Gaussian direction per weight tensor and rescale it to $0.25$, $0.5$, $1$, or $2$ times the norm of that tensor's change between the post-trained model and the corresponding DCLM donor, sharing directions across the four magnitudes. For unlearning, we apply $4$, $8$, $24$, or $48$ gradient-ascent updates (global batch $32$) on the saved Qwen3-1.7B math solutions (\S\ref{app:data}), capping each solution token's negative log-likelihood at $3$ and averaging over response tokens within each example (excluding prompts) and then equally across examples, using AdamW with $\beta=(0.9,0.95)$, no weight decay, gradient clipping at $1$, and a constant learning rate of \texttt{2.5e-6} without warmup. The frontiers in Figure~\ref{fig:unlearning}(a) pool all four settings for each alternative.

\textbf{Alternative data for donor construction. \ \ } For T\"ulu 3, we shuffle the conversations and apply the Qwen3 chat template with an empty thinking block for the final assistant response. We compute loss only on assistant responses and their end-of-message tokens (about $204$M supervised tokens). For MusicPile, we use all music notation from IrishMAN, KernScores, and JSB Chorales (about $209$M tokens) and fill the remaining budget with synthetic music conversations (about $91$M tokens). We retain the original formatting and apply next-token prediction throughout. For each alternative, Figure~\ref{fig:unlearning}(b) pools donor learning rates \{\texttt{1e-7}, \texttt{3e-6}\} for proofs and \{\texttt{1e-5}, \texttt{5e-5}\} for science, with the same task-finetuning and merging-scale sweeps as DCLM.

\section{Evaluation and analysis}
\label{app:eval}

\subsection{Task evaluation}

All performance figures use percentage units, including the mean proof grade divided by $7$.

\textbf{Decoding. \ \ } For proofs, the first stage allows $28{,}672$ generated tokens, and unfinished responses continue up to $49{,}152$ total tokens (inserting the thinking-end suffix at the stage boundary if thinking has not yet closed). For alignment, we use the upstream evaluation system prompt in the stock Qwen chat template and an $8{,}192$-token limit. For hard math, science, and AIME 2025, the limit is $32{,}768$ tokens.

\textbf{New task: proofs. \ \ } The prompt is ``Generate a rigorous proof to the following question:'' followed by the problem. GPT-6.1 Sol at medium reasoning effort grades the text after thinking, using the unchanged prompt, reference solution, and problem-specific grading guidelines of \citet{lmprovers2026qednano}.

\textbf{New task: alignment. \ \ } Only the visible response after \texttt{</think>} is passed to the judge; responses that do not close thinking receive an empty visible answer and score $0$ on all criteria.

\textbf{New task: hard math. \ \ } We average accuracy over eight attempts per held-out problem. The evaluator appends the boxed-answer instruction used below and scores final answers with its math-verification reward.

\textbf{New task: science. \ \ } The evaluation contains $200$ held-out multiple-choice questions with four choices each. We append ``Please reason step by step, and put the letter of your final answer within \texttt{\textbackslash boxed\{\}}.'' We read the last boxed letter after thinking; responses without a valid letter are incorrect. The metric is agreement with the reviewed reference answer. We obtain the $200$ questions by having GPT-6 Astra filter $700$ randomly sampled held-out question groups to remove ambiguous or incomplete items, and checking for training overlap via character $3$-to-$5$-gram TF-IDF cosine similarity (inspecting nearest matches at similarity at least $0.52$).

\textbf{Old task. \ \ } We use all $30$ AIME 2025 problems. We append ``Please reason step by step, and put your final answer within \texttt{\textbackslash boxed\{\}}.'' The answer is checked against the benchmark reference.

\subsection{Sharpness and frontier gain}
\label{app:sharpness}

We measure output-distribution sensitivity under additive Gaussian weight noise with standard deviation \texttt{1e-5}. At each fixed causal prefix, we compute the forward KL divergence from the unperturbed donor to its perturbed version, averaged over response tokens within each problem and then equally over problems and ten Gaussian directions evaluated with both positive and negative signs (twenty passes per donor). Figure~\ref{fig:sharpness-links} reports this mean multiplied by $10^6$.

The measurement uses $71$ independent held-out math solution traces (at most $16$K tokens each), scoring all response tokens with their full causal prefix. Error bars show $95\%$ percentile intervals from $2{,}000$ bootstrap resamples of problems and perturbation directions.

For frontier gain, let $B(a)$ be the best new-task score among the fixed controls (SFT with merging, grafting, and the unchanged post-trained model) with AIME accuracy at least $a$, and let $D(a)$ be the best score after adding the donor's complete sweep. With both metrics on a $0$--$100$ scale, we report $\frac{1}{100}\int_0^{a_{\max}}[D(a)-B(a)]\,da$, where $a_{\max}$ is the maximum control accuracy, computed separately for each task.

\textbf{Measurement coverage. \ \ } Figure~\ref{fig:sharpness-links} covers twelve FineWeb-Edu donors up to learning rate \texttt{5e-4}: all nine proof rates in \S\ref{app:training} and eight alignment rates \{\texttt{1e-6}, \texttt{3e-6}, \texttt{1e-5}, \texttt{3e-5}, \texttt{5e-5}, \texttt{1e-4}, \texttt{2e-4}, \texttt{5e-4}\}.

\end{document}

%% file: math_commands.tex
\usepackage{amsmath,amsfonts,bm}

\iftoggle{arxiv}{
    
    \def\eqref#1{equation~\ref{#1}}
}
{}

\def\1{\bm{1}}

\DeclareMathAlphabet{\mathsfit}{\encodingdefault}{\sfdefault}{m}{sl}
\SetMathAlphabet{\mathsfit}{bold}{\encodingdefault}{\sfdefault}{bx}{n}

%% file: specific_macros.tex
\newcommand{\lam}{\lambda}
\newcommand{\thpost}{\theta_{\text{post}}}

\definecolor{donorc}{HTML}{2980b9}
\definecolor{donorftc}{HTML}{9b59b6}
\definecolor{updatec}{HTML}{c0392b}

\newcommand{\thbase}{\theta_{\text{base}}}                      % officially released base model
\newcommand{\thbaseft}{\theta_{\text{base-ft}}}
\newcommand{\thsyn}{\textcolor{donorc}{\theta_{\text{sim}}}}                        % simulated pretrained model (donor)
\newcommand{\thsynft}{\textcolor{donorftc}{\theta_{\text{sim-ft}}}}                   % simulated pretrained model after finetuning on the new data
\newcommand{\Dpre}{\mathcal{D}_{\text{pre}}}                    % pretraining data for donor construction
\newcommand{\Dnew}{\mathcal{D}_{\text{new}}}                    % new-task continual learning data
\iftoggle{arxiv}
{
  
}
{
  
}